\documentclass[letterpaper]{article} 
\usepackage{aaai2027}  
\usepackage[hyphens]{url}  
\usepackage{graphicx} 
\usepackage{natbib}  
\usepackage{caption} 
\usepackage{booktabs}
\usepackage{array}
\usepackage{amsmath}
\usepackage{amssymb}

\title{From One Lesson to Every Child: Constraint-Grounded LLM Adaptation of Special-Education Materials}
\author{
    Dongjie Wang\textsuperscript{\rm 1},
    Ye Zhang\textsuperscript{\rm 1}\corresponding,
    Mao Tian\textsuperscript{\rm 2}\corresponding,
    Yanyong Huang\textsuperscript{\rm 3}
}
\affiliations{
    \textsuperscript{\rm 1}School of Information Science and Technology, Northeast Normal University, Changchun, China\\
    \textsuperscript{\rm 2}Changchun Humanities and Sciences College, Changchun, China\\
    \textsuperscript{\rm 3}Joint Laboratory of Data Science and Business Intelligence, Institute of Statistical Interdisciplinary Research, School of Statistics and Data Science, Southwestern University of Finance and Economics, Chengdu 611130, China\\
    wangdongjie100@nenu.edu.cn, zhangy923@nenu.edu.cn, tianmao@ccrw.edu.cn, huangyy@swufe.edu.cn
}

\begin{document}

\maketitle

\begin{abstract}
Every child deserves an education that enables them to learn, participate, and thrive; for students with disabilities in particular, personalization is not an optional preference but a fundamental necessity. While an Individualized Education Program (IEP) records each student’s needs, manually preparing compliant materials for every lesson exceeds teachers’ available time and effort. Although Large Language Models (LLMs) could reduce this workload, simple prompt-based interactions often fail to meet documented compliance requirements. Furthermore, repeated prompting introduces a regression risk, in which subsequent revisions create new violations that were absent from the preceding draft.
To address these challenges, we propose a constraint-grounded framework comprising a profile-to-constraint compiler, a rubric-grounded revision loop, and a deterministic verifier. The compiler translates student profiles into machine-checkable constraints to guide initial generation; the revision loop restates these constraints to reduce compliance drift; and the verifier checks outputs and provides rule-level evidence for teacher review. We evaluate the framework across multiple conditions, models, and languages, covering 3,487 generation cells.
Our evaluation shows that conditioning on the profile together with its constraints substantially improves compliance across all model tiers, raising rule-verified compliance on Chinese materials from 0.56--0.65 to 0.93--0.99. Explicitly restating constraints during revision further reduces compliance drift, while rubric grounding steers qualitative improvements toward appropriate language use and student-interest integration. Finally, we find that symbolic feedback supports verification but provides minimal direct improvement in generation quality.
\end{abstract}

\section{Introduction}
For students with disabilities, personalization is not a preference but a documented entitlement. An Individualized Education Program (IEP) records, for each student, requirements that may concern language level, sensory load, structure, cognitive chunking, or personal interests \cite{idea2004,ai2025the}. Honoring them is not the same as making a text easier to read: a usable material must preserve the lesson's content while satisfying that particular student's documented needs. The bottleneck is translation. Teachers must convert plan-level requirements into concrete decisions for every material, every student, and every school day, a burden that routinely exceeds available time where special-education staffing is limited \cite{kervick2025a,goldman2024using}. The computational problem is therefore not generating a lesson, but generating one faithful to both the source and the student's constraints.

\begin{figure}[t]
\centering
\includegraphics[width=\columnwidth]{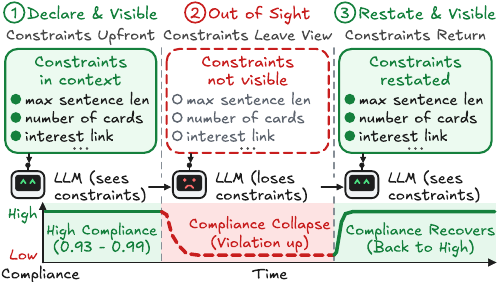}
\caption{Compliance trajectory under constraint visibility. Constraint-blind revision reduces rule compliance, whereas restating the constraints largely preserves it. Curves are schematic; 0.93--0.99 is the Chinese-side B1 range.}
\label{fig:mechanism}
\end{figure}

Large language models (LLMs) are natural candidates for this workload, yet the way they are typically used discards exactly the information adaptation depends on. A request to ``simplify this text'' may polish surface readability while ignoring the requirements that make the material usable for this student \cite{smirnova2025text,padovani2024automatic}. The deeper hazard is iterative. A revision meant to improve clarity can silently remove an accommodation the previous draft already satisfied, a regression consistent with broader evidence on iterative generation and faithfulness \cite{hein2025iterative,zhou2025refinecoder,yang2025the}. We call this failure mode \emph{compliance drift}. \textbf{Current evaluations are blind to it: they reward aggregate quality, fluency, or task success, but never ask whether revision preserves the requirements a draft already met.} Figure~\ref{fig:mechanism} shows the consequence: refinement improves the appearance of a draft while quietly eroding its documented compliance.

Our answer is a constraint-grounded framework built on one design principle: separate the three roles that prompt-based adaptation conflates, namely representing the student's requirements, improving the draft, and verifying the result. A \emph{profile-to-constraint compiler} translates a structured student profile into a machine-checkable constraint set $C(p)$ that conditions the initial generation. A \emph{rubric-grounded revision loop} improves the draft while restating $C(p)$ at every step, keeping the requirements visible exactly where drift arises; its critic scores pedagogical dimensions grounded in special-education and accessibility practice \cite{mesibov2004teacch,wcag21,sweller1988cognitive} that no single rule can capture. A \emph{deterministic verifier} then executes $C(p)$ against the completed material and returns rule-level evidence for teacher review. The verifier is an evidence layer, not a second uncalibrated judge: it separates what a machine can check from what only a teacher can judge.

\begin{figure*}[t]
\centering
\includegraphics[width=\textwidth]{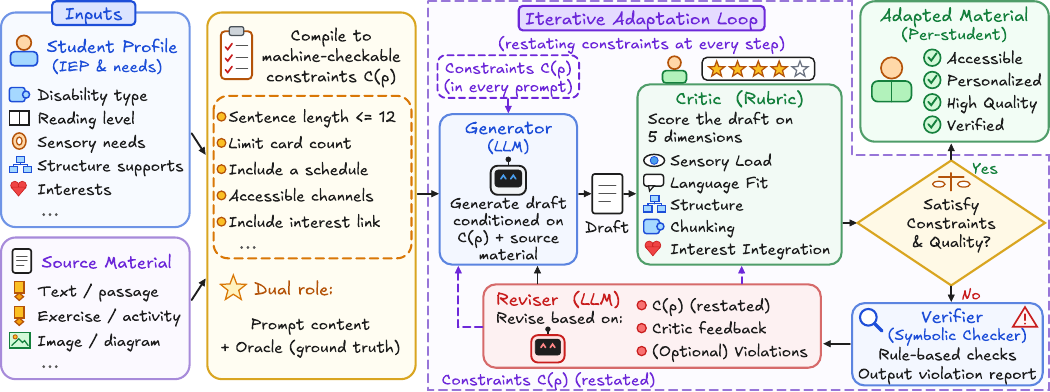}
\caption{Profile-conditioned constraint-grounded adaptation. A student profile is compiled into the machine-checkable constraint set $C(p)$, which, alongside the source material, serves both as generation context and as the verifier's evaluation target. The ladder varies the conditioning, critique, revision, and verification components separately.}
\label{fig:framework}
\end{figure*}

This decomposition is also an experimental instrument. We construct an adaptation ladder, six conditions that price, in turn, conditioning on the profile and its constraints, accessibility-guideline text, generic critique, rubric-grounded critique, and symbolic feedback (Figure~\ref{fig:framework}). Every contrast after the first changes a single design choice, so its effect is attributable to that choice. The ladder separates three questions a single end-to-end comparison cannot: whether the model sees the student's needs, whether those needs remain visible during revision, and whether domain-grounded critique reaches dimensions that generic critique overlooks.

Across 20 materials, 6 profiles, 2 languages, and 3 capability tiers (3,487 generation cells), the ladder delivers a clear verdict: compliance is won at conditioning, not iteration. Making the student's requirements visible is the single largest effect at every tier, lifting rule-verified compliance from 0.56--0.65 to 0.93--0.99 on the Chinese side; no later rung comes close. Revision is where compliance dies: constraint-blind refinement ends at a 0.79 pass rate where a single pass reaches 0.97, and restating the constraints inside every revision largely repairs it. Rubric grounding relocates quality gains toward the profile-dependent dimensions that generic critique improves less, such as integrating the student's interests. Symbolic feedback verifies but does not improve: it reports what a draft satisfies without measurably raising its quality, fixing its proper role as teacher-facing evidence. And a lightweight model stays within about six points of the mid tier on compliance, underscoring the central lesson that constraint visibility matters more than model scale for this task.

Our contributions are:

\begin{itemize}
    \item \textbf{A constraint-grounded formulation of IEP adaptation.} We represent documented student requirements as machine-checkable constraints that condition generation and remain available throughout revision.
    \item \textbf{A controlled audit of compliance preservation.} The adaptation ladder separates the effects of constraint-grounded conditioning, guideline text, iterative critique, rubric grounding, and symbolic feedback, exposing compliance drift as a failure of constraint visibility during revision.
    \item \textbf{A division of labor between critique and verification.} A literature-grounded rubric steers qualitative improvements toward profile-dependent pedagogical dimensions, while a deterministic verifier supplies teacher-facing evidence for hard requirements.
    \item \textbf{An evaluation across capability tiers and languages.} The results show that low-cost models can achieve compliance comparable to a stronger tier when the student's requirements are made explicit, while also identifying the remaining quality and judge-coverage limitations.
\end{itemize}

\section{Related Work}
This work sits in the AI-for-social-impact tradition: the societal domain supplies both the problem and the yardstick \cite{tomasev2020ai,shi2020artificial}. Three literatures border it. Each supplies a component our framework reuses, yet none measures the axis a per-child deployment turns on: whether iterative generation preserves a specific student's documented requirements once they are satisfied, the failure mode we call compliance drift.

\subsection{Iterative Refinement of LLM Outputs}

Critique-and-revise loops are the community's default remedy when one pass falls short, spanning clinical extraction \cite{hein2025iterative}, code \cite{zhou2025refinecoder}, agent behavior \cite{yang2025the}, and post-training refinement of latent reasoning \cite{wang2026efficientpost}; recent variants strengthen the critic via reinforcement learning \cite{xie2025teaching}, critique-revision training for structured outputs \cite{yu2026interactive}, and reflective correction in tool orchestration \cite{zhe2026reflective}. Two adjacent observations foreshadow our finding: iterative prompting can dismantle safety constraints on purpose \cite{chao2023jailbreaking}, and fluent regeneration drifts from source faithfulness often enough to sustain a survey of its own \cite{ji2023survey}. Every refinement study above still reports success as movement on a quality metric. In contrast, we treat refinement as the object under audit rather than the remedy: our ladder measures whether revision preserves requirements a draft already met, quantifies the compliance lost by a constraint-blind loop, and shows that restating the student's constraints inside every revision prompt repairs most of the loss.

\subsection{LLM Evaluation and Judging}

LLM judges increasingly stand in for human assessors, from relevance judgment \cite{rahmani2024llmjudge} to criteria-decomposed rubric scoring \cite{farzi2024best}. Education-facing studies ask whether such judges deliver consistent, accurate feedback \cite{seo2025large}, while clinical deployments still route validation through expert panels \cite{javid2024evaluation,deschepper2025expert,martini2026expert}. When the judge is an LLM, it typically works free-standing: its criteria are generic, and its score doubles as the ground truth. We invert both choices: our rubric dimensions are anchored in special-education literature and paired with machine-checkable proxies, compliance is arbitrated by a deterministic verifier rather than the judge, and content fidelity is scored only at evaluation time and withheld from the revision loop, so one axis always remains outside the loop.

\subsection{AI for Accessible Education}

Generation for young or atypical readers centers on text simplification evaluated against human experts writing for children \cite{smirnova2025text}, extended to language disorders \cite{padovani2024automatic} and supported by child-language resources \cite{tirico2026modelling}; a parallel line generates personalized learning content at scale \cite{zhang2025research,li2026comparative,morita2025genaireading}. Within special education, AI serves as workload relief for teachers \cite{goldman2024using} and as support for Individualized Education Program practice \cite{ai2025the,niqotaini2026enhancing}. What this field contributes is ground truth: Universal Design for Learning \cite{cast2018udl,ibrahim2025the,stephens2025universal}, TEACCH structured teaching \cite{mesibov2004teacch}, and WCAG \cite{wcag21} specify what accessible material looks like, while cognitive load theory \cite{sweller1988cognitive,twabu2025enhancing}, sensory-processing evidence \cite{robertson2017sensory}, interest-based instruction \cite{gunn2016interests}, and readability formulas \cite{kincaid1975derivation} make pieces of that specification measurable. Yet these frameworks circulate as checklists for human designers, and the evaluations above score aggregate simplicity or engagement rather than one child's documented entitlements. We instead take the individual student as the unit of analysis: a deterministic compiler turns each profile into a machine-checkable constraint set that both conditions generation and serves as the evaluation oracle \cite{chan2021controllable}, so these frameworks stop being advisory checklists and become the standard the model is instructed with and graded against.

\section{Computationalizing IEP Practice}\label{sec:problem}
Our formulation translates the IEP's own structure rather than abstracting away from it: the document's accommodation fields become a profile, each documented requirement becomes a checkable predicate, and the document as a whole becomes a constraint set that first conditions generation and later grades it. A profile $p$ is a structured record with three parts, mirroring the fields of an IEP \cite{ai2025the}: traits (diagnosis category, reading level, attention and sensory characteristics), interests (topics that anchor examples), and supports (accommodations such as visual schedules or reduced text density). Profiles are expressive but not checkable: no rule engine can verify that a paragraph respects a student's frustration tolerance. We therefore separate what a profile means from what it measurably entails.

A deterministic compiler closes this gap by mapping $p$ to a constraint set $C(p)$: a finite collection of machine-checkable predicates over candidate materials, each evaluating a draft to $0$ or $1$. The profile's support needs select one of three presentation modes (visual cards, short chunks, or audio narration), and each mode carries its own numeric bounds. The predicates fall into five families: text-length caps, required structure elements, unit-count and duration bounds motivated by working-memory limits \cite{twabu2025enhancing}, support elements such as an interest link or tactile tip, and bans on phrasing that depends on a channel the student cannot rely on. Compilation is rule-based and involves no model call, so the same profile always yields the same constraint set. Requirements without a predicate, such as literal wording, reach the model only as text, and the one audio-phrasing ban is stated in the profile text.

Adaptation itself is constrained generation rather than open-ended rewriting \cite{chan2021controllable,zhe2025constraint}. Given a source material $M$ and a profile $p$, a system emits drafts $M_1, \ldots, M_T$ over at most $T$ rounds and returns the last one. The returned draft should parse against a fixed output schema, satisfy every constraint in $C(p)$, and, subject to both, maximize quality on the rubric dimensions defined in the next section. The interface is thus fixed: a material and a profile go in; an adapted material comes out, with a record of the checks it passes.

Four measurements follow. Schema validity is reported separately: a draft that breaks the schema counts as a structural failure but stays in the other averages. Compliance is the pass rate over $C(p)$,
\begin{equation}
\operatorname{pass}(M_t, p) \;=\; \frac{1}{\lvert C(p) \rvert} \sum_{c \in C(p)} c(M_t),
\label{eq:pass}
\end{equation}
computed by executing every predicate in $C(p)$ against draft $M_t$. Revision introduces the third measurement. For requirements already satisfied at round $t$, preservation asks whether they still hold at round $t{+}1$, and drift is its aggregate failure,
\begin{equation}
\operatorname{drift}_t \;=\; 1 - \frac{\sum_{c \in C(p)} c(M_t)\, c(M_{t+1})}{\sum_{c \in C(p)} c(M_t)},
\label{eq:drift}
\end{equation}
the share of requirements satisfied at one round that no longer hold at the next. In the pilot's generic-critic loop without $C(p)$, 11.5\% of satisfied requirements (21 of 182) were lost at the next round, against 1.6\% (3 of 187) once $C(p)$ was restated. Finally, rubric quality, scored by a judge panel, measures what compliance cannot: whether the adaptation serves the student rather than merely obeying a checklist.

The pivotal property of this formulation is the dual role of $C(p)$. Serialized into a prompt, it is an instruction; executed by the checker, it is the evaluation oracle. The model is therefore graded against requirements it was, or was not, shown, which makes declared-versus-undeclared conditioning and revision drift measurable. The adaptation ladder that follows holds the oracle role fixed and varies only the instruction role: which steps see $C(p)$, and at which rounds.

\section{Methodology}\label{sec:method}

\subsection{Framework Overview}

Given a lesson and one student's documented needs, the framework must produce a material the student can use and evidence the teacher can trust. Figure~\ref{fig:framework} traces the path: a rule-based compiler first turns the student's profile into a checklist of machine-checkable requirements, the constraint set $C(p)$; a \emph{generator} drafts the adapted material with those requirements in view; a \emph{critic} judges whether the draft serves this particular student and says what to change; \emph{revision} rewrites the draft with the checklist restated, so improvement is less likely to cost a need already met; and a deterministic \emph{checker} replays every requirement against the final material as an item-by-item report for the teacher. The design principle is separation of roles: the critic improves what only judgment can see, the checker reports what rules can test, and the same compiled requirements instruct generation, guard revision, and grade the result. The next three subsections detail the modules in turn.

\subsection{Conditioned Generation}

A model cannot comply with requirements it never sees, and drafting is the cheapest place to supply them: conditioning changes one prompt, whereas every later remedy adds model calls. The generation prompt therefore assembles the source material, an adaptation instruction, and a fixed output specification, together with whatever the condition discloses about the student: only an output format matched to the presentation mode, or also the rendered profile $p$ with the compiled text of $C(p)$ as an explicit \texttt{REQUIREMENTS} block, optionally preceded by an accessibility-guideline digest. The model returns the draft $M_1$ as a structured artifact that must parse against the output schema of the previous section. What the prompt discloses about the student is the main lever the ladder varies at this stage.

\subsection{Rubric-Grounded Critique}

A generic critic reads the profile but is not told which properties make a material usable by that student. The rubric names them. Each of the five dimensions in Table~\ref{tab:rubric} pairs a literature anchor, which fixes what the dimension means, with a coarse machine proxy in $C(p)$, which checks part of it: sensory load rests on autism sensory-processing research and WCAG 2.1 \cite{robertson2017sensory,wcag21}, language fit on readability formulas \cite{kincaid1975derivation}, structural predictability on TEACCH structured teaching \cite{mesibov2004teacch}, cognitive chunking on cognitive load theory \cite{sweller1988cognitive}, and interest integration on evidence for special-interest motivation \cite{gunn2016interests}. The anchor makes every score traceable to a citation; the proxy ties it to a number. At round $t$ the rubric critic returns per-dimension scores, a pass or revise verdict, and natural-language feedback $f_t$.

\begin{table}[t]
\centering
\small
\setlength{\tabcolsep}{3pt}
\begin{tabular}{@{}>{\raggedright\arraybackslash}p{54pt} >{\raggedright\arraybackslash}p{93pt} >{\raggedright\arraybackslash}p{79pt}@{}}
\toprule
Dimension & Literature anchor & Machine proxy in $C(p)$ \\
\midrule
Sensory load & ASD sensory processing \cite{robertson2017sensory}; WCAG 2.1 \cite{wcag21} & no phrasing that relies on an inaccessible visual or auditory channel \\
Language fit & plain-language and readability research \cite{kincaid1975derivation}; literal language in ASD & caps on sentence, chunk, or narration length \\
Structural predictability & TEACCH structured teaching \cite{mesibov2004teacch} & schedule-preview length, complete quiz items \\
Cognitive chunking & cognitive load theory \cite{sweller1988cognitive} & number of cards, chunks, or sections; seconds per chunk \\
Interest integration & special-interest motivation in ASD \cite{gunn2016interests} & interest link present (visual mode) \\
\addlinespace
Content fidelity (judge only) & hallucination and faithfulness auditing \cite{ji2023survey} & none; rated from the adapted text \\
\bottomrule
\end{tabular}
\caption{The five critic dimensions, each anchored in special-education literature and paired with a partial machine proxy in $C(p)$; each proxy applies in the presentation modes that contain the element. Content fidelity is judge-only and withheld from the critic.}
\label{tab:rubric}
\end{table}

A sixth dimension, content fidelity \cite{ji2023survey}, is scored only by the evaluation judges and never shown to the critic. Because the loop never optimizes fidelity, evaluation keeps one axis outside it. The judges rate fidelity from the adapted material without the source text, so the score reflects apparent soundness, not verified agreement with the source.

\subsection{Constraint-Aware Revision}

The failure mode this module targets is compliance drift: a loop that revises without seeing the constraints steadily discards requirements earlier drafts already satisfied, while restating the constraints inside every revision prompt preserves most of them, a contrast our drift audit quantifies. Revision, not generation, is where compliance dies. Every revision prompt therefore restates $C(p)$, as the same \texttt{REQUIREMENTS} block the generator saw; the constraint-blind loop survives only in the pilot, where its cost is measured rather than paid.

The loop itself is short. Writing $M_1$ for the conditioned generation draft and $f_t$ for the critic feedback at round $t$, each loop condition runs
\begin{equation}
M_{t+1} = \operatorname{Revise}\bigl(M_t,\, f_t,\, C(p)\bigr), \qquad 1 \le t < T,
\label{eq:revise}
\end{equation}
up to a small round cap $T$, exiting early when the critic issues a pass or proposes no fixes. In the condition named +SYM below, the checker's violation report $V_t$ is added to the feedback term of Equation~\ref{eq:revise}, so the revision repairs violations by name, and early exit also requires $V_t$ to be empty; at the cap, the last draft is returned with any remaining violations.

\subsection{The Adaptation Ladder}

A district adopting this pipeline buys components with scarce money and scarcer teacher time, so every claim must be attributable: when a design choice moves compliance or quality, we should know which factor is responsible. We therefore evaluate the framework as a ladder of six conditions, labeled B0 through B4 plus +SYM.

B0 is today's practice: plain simplification with neither profile nor constraints in the prompt, only the output format of the student's presentation mode. B1 adds the rendered profile $p$ and the compiled text of $C(p)$; B2 further adds a digest of accessibility guidelines (UDL, TEACCH, WCAG), both as a single generation pass. B3 adds a generic critique-and-revise loop whose critic sees neither the rubric nor the constraints, reproducing the community's default remedy; B4 swaps in the rubric-grounded critic of Table~\ref{tab:rubric}; +SYM further injects the checker's violation report into every revision. All three loop conditions seed generation with the B1 prompt, so what varies between them is only the loop. Each contrast then verifies one claim: B0 to B1 asks whether seeing the student's needs matters at all (the one contrast that bundles two factors, the profile and its declared constraints, whose separate effects we do not estimate); B1 to B2 prices general guideline text; B1 to B3 prices generic iteration; B3 to B4 prices critic grounding; and B4 to +SYM prices symbolic feedback. The results ahead will recommend B1 by default and B4 where quality justifies its cost, with the verifier kept as the teacher-facing evidence layer.

\section{Experiments}
\begin{table*}[t]
\centering
\small
\begin{tabular}{l rrr rrr rr}
\toprule
& \multicolumn{3}{c}{flash-lite} & \multicolumn{3}{c}{flash} & \multicolumn{2}{c}{pro} \\
\cmidrule(lr){2-4} \cmidrule(lr){5-7} \cmidrule(lr){8-9}
Condition & Schema & Rule & Judge & Schema & Rule & Judge & Schema & Rule \\
\midrule
B0 (generic simplify)      & \textbf{1.000} & 0.604 & 3.79 & 0.950 & 0.561 & 4.01 & \textbf{1.000} & 0.650 \\
B1 (+ profile and $C(p)$)   & \textbf{1.000} & 0.933 & 4.47 & \textbf{1.000} & \textbf{0.973} & 4.50 & \textbf{1.000} & \textbf{0.985} \\
B2 (+ guideline digest)    & \textbf{1.000} & \textbf{0.971} & 4.49 & 0.992 & 0.958 & 4.46 & \textbf{1.000} & \textbf{0.985} \\
B3 (+ generic critic)      & 0.992 & 0.924 & 4.58 & 0.992 & 0.944 & 4.61 & 0.983 & 0.959 \\
B4 (+ rubric critic)       & \textbf{1.000} & 0.911 & \textbf{4.62} & \textbf{1.000} & 0.955 & 4.64 & 0.983 & 0.970 \\
+SYM (symbolic verifier)    & 0.992 & 0.907 & 4.61 & \textbf{1.000} & 0.967 & \textbf{4.67} & \multicolumn{2}{c}{--} \\
\bottomrule
\end{tabular}
\caption{Main results, Chinese (deployment) side: schema validity, rule-verified pass rate, and judge quality (1--5) across the six conditions and three tiers; judge coverage 96--97\% for lite/flash, pro scored on rule metrics (115 of 120 cells at B4). Best per column in \textbf{bold}.}
\label{tab:main}
\end{table*}

\begin{figure*}[t]
\centering
\includegraphics[width=\textwidth]{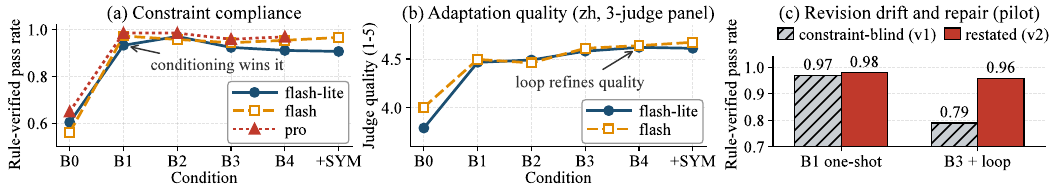}
\caption{Constraint visibility, not iteration, drives compliance: (a) rule-verified pass rate across three tiers and (b) judge quality on the two judged tiers (zh); (c) in the pilot, a constraint-blind revision loop ends at 0.79 against 0.97 for a single pass; restating $C(p)$ restores 0.96.}
\label{fig:ladder}
\end{figure*}

\subsection{Experimental Setup}

\subsubsection{Student Profiles.}
The six student profiles are authored from practice, not sampled from a generator. We interviewed practicing teachers at a college of special education, and only teachers, never students, about the accommodation patterns their classrooms document: diagnosis categories, reading levels, attention and sensory characteristics, anchoring interests, and IEP supports. From these accounts we hand-wrote six de-identified composite profiles, removing every name and identifying detail, so no real student's record enters the study. Each profile instantiates the traits, interests, and supports fields of our problem formulation, grounding each constraint set $C(p)$ in documented classroom practice while keeping the study free of sensitive data.

\subsubsection{Materials, Conditions, and Protocol.}
We cross 20 source materials with the 6 profiles, 2 languages (Chinese and English), the six prompting conditions of the Methodology section (B0--B4 and +SYM), and three model tiers, all decoded at temperature 0; API quota limited the pro tier to Chinese, with too few +SYM cells (14) to report. The revision conditions run the loop of Equation~\ref{eq:revise} with round cap $T{=}3$. Each cell is generated once by design, so uncertainty is bootstrapped over cells rather than seeds. The run produced 3,487 cells, or 6,668 drafts counting intermediate revisions, and rule metrics are complete for all generated cells.

\subsubsection{Model Family and Tiers.}
All generation uses three tiers of one family: \texttt{gemini-3.1-flash-lite}, \texttt{gemini-2.5-flash}, and \texttt{gemini-2.5-pro}. Restricting to a single family is a design choice: the deployment question is whether the \emph{budget} tier suffices for resource-constrained districts; holding the family fixed while varying only the tier isolates capability from confounds of architecture, training data, and alignment, and a shared API with temperature-0 decoding keeps the setup uniform. Claims are accordingly scoped to tiers within one family; the compiler and prompts are model-agnostic by construction, and cross-family validation is future work.

\subsubsection{Metrics.}
Rule-verified constraint pass rate is the primary ground truth, computed by the deterministic checker emitted alongside each $C(p)$. Quality is rated 1--5 by a three-model panel (\texttt{gemini-3.5-flash}, \texttt{gemini-3-flash-preview}, \texttt{gemini-2.5-flash}) in the criteria-based style of recent LLM-judging work \cite{rahmani2024llmjudge,farzi2024best}, under a strict full-panel rule: a cell enters the judge averages only when all three panelists return valid ratings. Schema validity, the fraction of cells parsing into the required JSON structure, is reported as a third, structural layer.

\subsection{Experimental Results}

\subsubsection{Which Condition Produces Compliant Materials?}
Table~\ref{tab:main} and Figure~\ref{fig:ladder}a,b point to a single step: \textbf{adding the student profile and its constraints to the prompt (B0 to B1) is the largest improvement in rule pass on all three tiers and in judge quality on both judged tiers}. Rule pass rises from roughly 0.6 to 0.93--0.99, the bootstrapped gain is $+0.33$ to $+0.41$ depending on tier with no interval near zero, and no later condition changes either metric comparably. Judge quality moves in step, climbing from 3.79 to 4.47 on the budget tier and from 4.01 to 4.50 on the mid tier at the same rung, itself the largest single-step quality gain in Table~\ref{tab:main}; even the largest schema dip, 0.950 at B0 on the mid tier, returns to 1.000 at B1. A bare ``simplify this text'' prompt (B0) violates more than a third of the machine-checkable requirements; most violations disappear as soon as the requirements enter the prompt (B1). Adding the guideline digest (B2) helps only the weakest model, by a few points over B1 on the budget tier, while the stronger tiers gain nothing from it. After B1, compliance stays within a narrow band and only judge quality tends to rise. Compliance, in short, comes from letting the model see the requirements, not from iterating on the draft.

\begin{figure}[t]
\centering
\includegraphics[width=\columnwidth]{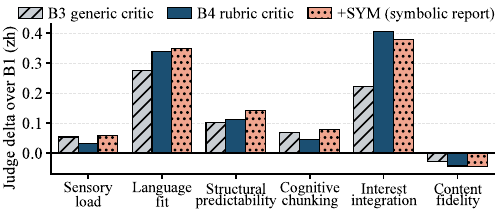}
\caption{Rubric grounding relocates refinement gains: per-dimension judge deltas over B1 (zh) show the rubric critic (B4) moving profile-dependent dimensions that the generic critic (B3) improves less.}
\label{fig:dimensions}
\end{figure}

\begin{figure*}[t]
\centering
\includegraphics[width=\textwidth]{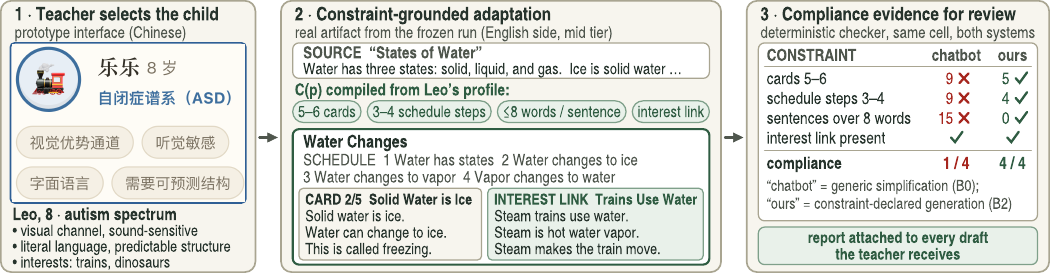}
\caption{What the teacher sees on one cell of the frozen run. Left: prototype interface (Chinese); classroom use awaits the expert study. Middle: $C(p)$ compiled from a de-identified profile, and the material it produced (English, mid tier). Right: the checker's evidence: generic simplification (B0) violates three of four constraints; declaring $C(p)$ (shown: B2) satisfies all four.}
\label{fig:teacher}
\end{figure*}

\subsubsection{Robustness Across Tiers and Languages.}
Does this pattern depend on a particular tier or language? Table~\ref{tab:main} shows it does not. \textbf{The budget tier stays within about six points of the mid tier on compliance} under every condition, with neither dominating, so a short-staffed district running the cheapest model gives up little on the student's documented needs, exactly where staffing shortages are most severe \cite{kervick2025a}. The English side shows the same dominant B0-to-B1 gain in rule pass; English judge scores run slightly above Chinese but with lower coverage. Schema validity stays near ceiling everywhere, and its largest Chinese-side dip occurs at B0, before any constraint enters the prompt: declaring constraints shows no structural cost.

\subsubsection{Can the Quality Scores Be Trusted?}
Every quality claim ahead rests on the judge columns of Table~\ref{tab:main}, so we first validate the measurement instrument itself. A trustworthy panel must pass two checks. First, it must agree with objective reality: over 1,395 Chinese-side cells, materials that pass more rule checks also receive higher judge scores (Pearson $r \approx 0.54$). This middle value suggests the panel tracks the rules yet still measures quality they cannot express. Second, its members must agree with one another: the three panelists' cell averages fall within one point of each other on 97\% of cells, and item-level agreement is moderate (Krippendorff's $\alpha = 0.550$), comparable to published LLM-evaluator studies in education \cite{seo2025large,coleman2024intercoder}. The panel passes both checks, and the quality analyses that follow lean on it within two boundaries: the full-panel rule keeps 96--97\% of Chinese-side cells in the averages but fewer English ones, and the pro tier is reported on rule metrics alone because it has no panel ratings. One panelist also shares a generation model with the systems under test, a circularity the rule layer bounds and the coming expert study will break.

\subsubsection{Revision Drift and Its Repair.}\label{sec:drift}
Does revision preserve the requirements a draft already meets? Figures~\ref{fig:mechanism} and \ref{fig:ladder}c answer no, unless the constraints remain in the prompt. In the pilot audit, a revision loop that could not see the constraints reached a rule pass of only 0.79, against 0.97 for a single pass, and its final drafts violated seven constraint types against one; restating $C(p)$ inside each revision prompt restored 0.96. The main run, with ten times the materials and this repair in place, still shows the same signature in weaker forms: the revision conditions (B3, B4, +SYM) in Table~\ref{tab:main} sit slightly below B1 on rule pass, and \textbf{the only two lite and flash cells that never yielded parseable output both failed during revision}. Revision is therefore the risky stage: it can break requirements a draft already met, and even the validity of the output itself, unless the constraints stay visible in every prompt.

\subsubsection{What Does Iteration Improve?}
If revision does not improve compliance, what does it improve? On the aggregate judge score the rubric critic (B4) and the generic critic (B3) differ by less than 0.04 points on each tier; Figure~\ref{fig:dimensions} breaks the score into its six dimensions and shows that the two critics improve different things. \textbf{The rubric critic improves student-specific dimensions more than the generic critic does}: measured against B1, it raises language fit and interest integration by about 1.2 and 1.8 times the generic critic's margin, averaged over the two tiers. A likely reason is specificity: both critics read the profile, but only the rubric names the dimensions to check. Iteration therefore changes where quality lands rather than how much there is.

\subsubsection{Symbolic Feedback: Verification, Not Improvement.}
The final comparison, B4 versus +SYM, asks whether feeding the checker's violation reports back into revision raises quality. We find no reliable gain: \textbf{+SYM and B4 differ by less than 0.04 points} on both tiers, and the bootstrap intervals for the difference straddle zero. The verifier is still worth keeping, for a different reason: its reports list remaining violations and record which requirements the final material satisfies, so each draft reaches the teacher with compliance evidence attached (Figure~\ref{fig:teacher}) and checking it becomes a brief review \cite{goldman2024using}. The cost comparison leads to the same recommendation. A single-pass condition (B1, B2) makes one model call; a revision condition (B3, B4, +SYM) averages five to six calls and about seven times the tokens, yet this extra spending does not raise compliance. The practical rule on a fixed budget: always put the constraints in the prompt, which adds no model call and brings most of the compliance gain, and pay for revision only when a material's quality justifies the cost.

\section{Conclusion}
\looseness=-1
This paper asked how a language model can adapt teaching materials to a student's documented needs without silently violating them. Our answer is a constraint-grounded framework: a compiler turning teacher-informed, de-identified profiles into machine-checkable constraint sets, a revision loop restating those constraints at every step, and a deterministic verifier returning item-by-item evidence for the teacher. A six-condition comparison over two languages and three Gemini tiers priced each design choice, with consistent findings: compliance is won when documented needs are visible at generation and lost when revision proceeds without them; rubric grounding steers quality gains toward the profile-dependent dimensions generic critique improves less; symbolic feedback verifies without measurable quality gains, serving as the teacher's evidence layer; and the cheapest tier stays close to the mid tier on compliance. The recipe travels to any practice documenting individual needs in checkable form: compile them into constraints, keep them visible, hand the evidence to the professional. Future work centers on the blind expert study underway with practicing teachers and cross-family validation of the compiler; deployment stays draft-only and teacher-governed until learning-outcome evidence arrives. Constraint visibility is finally an ethic of inclusion: a child who perceives the world differently is owed a lesson built for that way of perceiving, a promise kept per child, at scale.

\section{Acknowledgments}

This work was supported in part by the NSFC under Grant No.~62607014, Jilin Education Department Project under Grant No.~JJKH20271968KJ, the Fundamental Research Funds for the Central Universities under Grant No.~2412026QD020, the 2025 Social Science Research Project of the Education Department of Jilin Province, ``Global Patterns of Inclusive-Education Teacher Training and the Construction of a Jilin Approach'' (Project No.~JJKH 20251699 SK), and the National Natural Science Foundation of China (Nos.~72671244, 72495122, and 72621003).

\bibliography{references}

\end{document}